\documentclass[10pt,twocolumn,letterpaper]{article}

\usepackage{cvpr}              

\newcommand{\papername}{Contact-WAM\xspace}

\usepackage{xspace}
\usepackage{pifont}
\usepackage{colortbl}
\newcommand{\cmark}{\ding{51}}
\newcommand{\xmark}{\ding{55}}
\definecolor{oursrow}{gray}{0.92}
\newcommand{\hd}[2]{\begin{tabular}{@{}c@{}}\textbf{#1}\\\textbf{#2}\end{tabular}}
\usepackage{fontawesome5}

\definecolor{cvprblue}{rgb}{0.21,0.49,0.74}
\usepackage[pagebackref,breaklinks,colorlinks,allcolors=cvprblue]{hyperref}

\def\confName{CVPR}
\def\confYear{2027}

\title{Contact-WAM: Unifying Geometry and Touch in World Action Models}

\author{\begin{tabular}[t]{@{}c@{}}
Arman Akbari$^{1,2,*}$ \quad
Fan Zhang$^{1,3,*}$ \quad
Christopher Hazard$^{1}$ \quad
Haoming Li$^{1,4}$ \\
Mahimana Bhatt$^{1}$ \quad
Cheng Fei$^{1}$ \quad
Yu Ding$^{1,\dagger}$ \quad
Jian Zheng$^{1,*,\dagger}$ \\[6pt]
{\small $^{1}$RoboForce \quad $^{2}$Northeastern University \quad $^{3}$University of Houston \quad $^{4}$Arizona State University} \\[6pt]
{\small $^{*}$Equal contribution \quad $^{\dagger}$Corresponding author} \\[4pt]
{\small \faGlobe \;Project Page:~\href{https://roboforce-ai.github.io/contact-wam/}{\texttt{https://roboforce-ai.github.io/contact-wam/}}}
\end{tabular}}

\begin{document}
\twocolumn[{%
\renewcommand\twocolumn[1][]{#1}%
\maketitle

\vspace{-3.9em}
\begin{center}
  \centering
  \captionsetup{type=figure}
  \includegraphics[width=\textwidth]{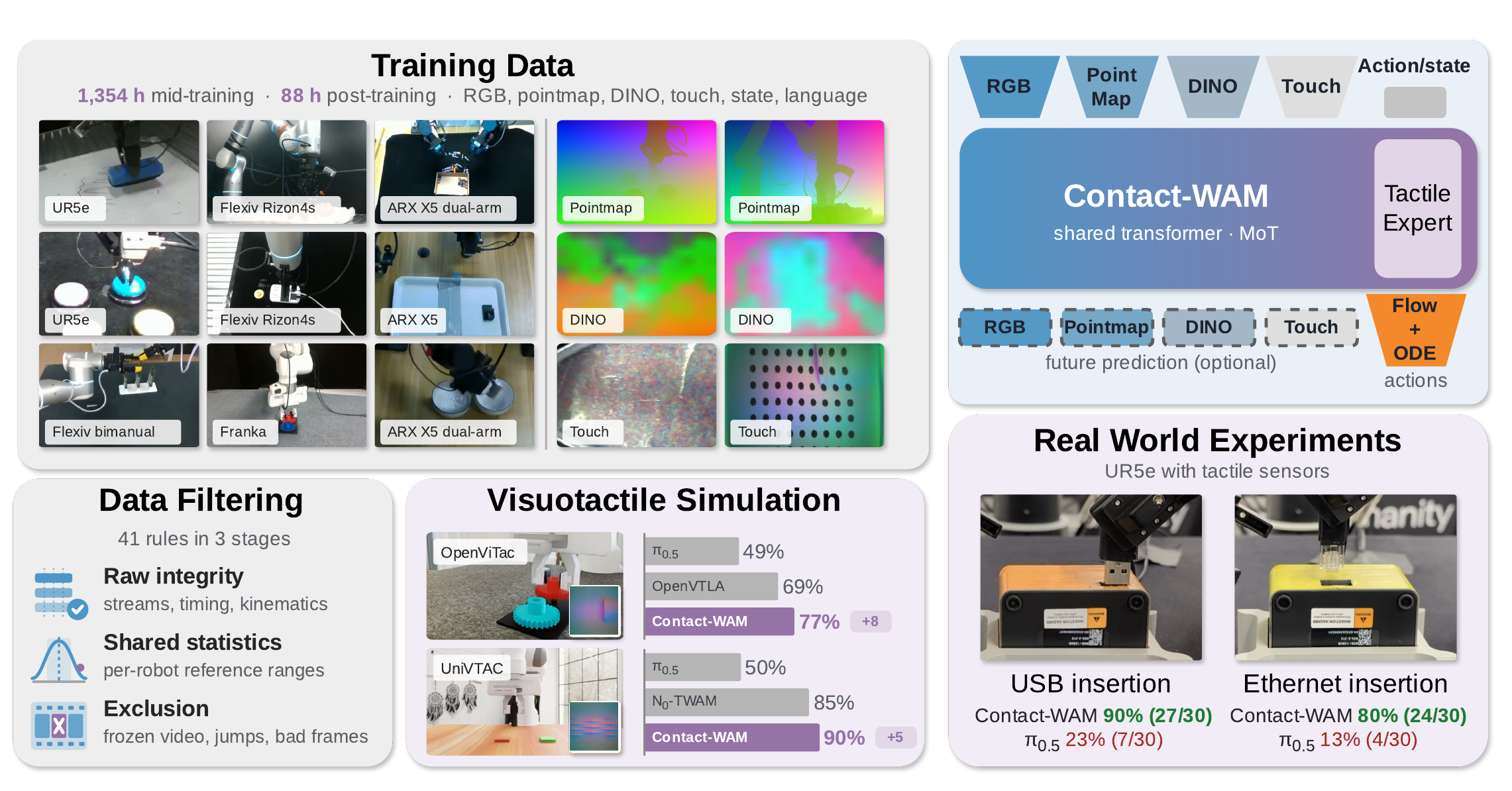}
  \captionof{figure}{\textbf{Overview.} Multi-embodiment visuotactile demonstrations (top left), curated by our filtering pipeline (bottom left), train \papername to predict future RGB, pointmap, DINO features and touch together with actions (top right). A single checkpoint outperforms prior methods on two visuotactile simulation benchmarks (bottom center) and on real-world USB and Ethernet insertion (bottom right).}
  \label{fig:teaser}
\end{center}%
\vspace{-0.5em}
}]

\begin{abstract}
World action models learn how the world responds to a robot's motion by generating future observations together with actions. Most of them, however, predict only future camera images, while contact-rich manipulation also depends on the 3D geometry needed to align parts and on contact that only touch reveals. We present \papername, a 10.5B-parameter unified world action model that jointly predicts the future appearance, 3D geometry, semantic features and touch of a scene together with actions. To give touch its own capacity, a tactile expert is connected to a shared transformer through a Mixture of Transformers, and touch remains an optional input. To train it at scale, we curate visuotactile demonstrations from open-source datasets through our filtering pipeline, mid-train \papername on 1,354 hours of multi-embodiment data, and continue training it on contact-rich data with diverse tactile sensors. To reduce the latency of generating actions, \papername is trained with an ODE decoder that generates each action chunk in a single forward pass, $4.3\times$ faster than few-step flow decoding. With a single checkpoint for all tasks, \papername reaches 90.3\% on UniVTAC and 77.1\% on OpenViTac, outperforming prior methods that train a separate policy for each task. On UniVTAC, the ODE decoder also raises success over flow decoding of the same model from 82.2\% to 90.3\%. In the real world, \papername succeeds in 90\% of USB and 80\% of Ethernet insertions against 23\% and 13\% for $\pi_{0.5}$,
and removing touch lowers its success to 30\% and 27\%.

\end{abstract}    
\section{Introduction}
\label{sec:introduction}
World action models (WAMs)~\cite{uva,lingbotva,dreamzero,flux3action,fastwam} jointly predict future observations and robot actions, so that the policy learns how the world responds to its motion and not only which action to take. The world they predict, however, is what the cameras observe, and in contact-rich manipulation much of the state that decides success is not visible in it~\cite{calandra2018more,pmlr-v270-huang25e,adeniji2025feel,survey}. Aligning a connector with a port or placing a part in a tight fixture depends on the 3D geometry of the scene, which RGB frames convey only indirectly~\cite{alignment,alignment2}. Whether the part is seated, whether an object slips, and how hard or rough it is depend on the contact itself, which the gripper hides from the cameras and only touch reveals. A world action model for contact-rich manipulation should therefore predict not only how the scene will look, but also its geometry and what the robot will feel.

Recent work extends world action models along one of these axes at a time. Some predict depth or 3D structure together with the actions~\cite{xwam,alignment,alignment2}, while others predict future touch alongside the camera views~\cite{n0twam,tacdyn,dreamtac,tactilewam,tacwam}. Contact-rich manipulation, however, needs both at once, geometry to bring the parts into alignment and touch to resolve the contact once they meet. Predicting them in one model raises three challenges. First, touch is sparse and far less abundant than video, and feeding it into a large video model can disturb the visual representation that makes the model worth using~\cite{tactilewam,n0twam}. Second, visuotactile data is scarce and spread across robots and tactile sensors that produce different signals, and most of it provides no depth from which to learn geometry. Third, generating several future modalities over many denoising steps makes every action chunk slow, which limits how fast the policy can react to contact.

We present \textbf{\papername}, a unified world action model that jointly predicts the future appearance, 3D geometry, semantic features and touch of a scene together with a chunk of actions (\cref{fig:teaser}). To keep touch from disturbing the visual representation, \papername processes every non-tactile stream in a shared transformer and touch in a separate tactile expert, connected through a Mixture of Transformers, so that touch has its own capacity while every stream still reads the others through joint attention. Touch is dropped from part of the training samples, so the same model serves robots with and without tactile sensors. To overcome the scarcity of visuotactile data, we develop a filtering and curation pipeline that gathers high-quality demonstrations from contact-rich open-source datasets and generates a pointmap for every frame, since none of them provides depth. We mid-train \papername on 1,354 hours of multi-embodiment demonstrations, which bring diversity in tasks, environments and robots, and then continue training it on 88 hours of contact-rich data from multiple datasets, which brings diversity in tactile sensors.

Predicting several future modalities over many denoising steps, however, makes acting slow. With flow matching, every action chunk requires running the full model once per denoising step. \papername therefore adds an ODE decoder~\cite{odepolicy}, a small network that, instead of denoising the chunk, learns how the action changes from one control tick to the next and integrates the chunk tick by tick. It needs a single forward pass of the model, from which it reads one condition per tick in the hidden states of the action tokens. The flow-matching objective on every stream, including the actions, is kept during training to teach the model how the world evolves, while actions are decoded with the ODE decoder in a single pass, $4.3\times$ faster than few-step flow decoding and with higher success.

We evaluate \papername on the UniVTAC~\cite{univtac} and OpenViTac~\cite{openvitac} visuotactile simulation benchmarks and on real-world insertion tasks. With a single checkpoint for all tasks of each benchmark, while prior methods train a separate policy for each task, \papername achieves state-of-the-art average success rates of 90.3\% on UniVTAC and 77.1\% on OpenViTac. In the real world, it outperforms $\pi_{0.5}$~\cite{pi05} by 66.7 points on average over the two insertion tasks, and removing touch at test time lowers its average success from 85\% to 28.3\%, showing that the policy relies on touch to complete contact-rich tasks.
In summary, our contributions are:
\begin{itemize}
  \item We present \textbf{\papername}, a unified world action model that jointly predicts the future appearance, 3D geometry, semantic features and touch of a scene together with actions. A tactile expert connected to a shared transformer through a Mixture of Transformers gives touch its own capacity, and touch is an optional input, so the same model serves robots with and without tactile sensors.
  \item We develop a filtering and curation pipeline that gathers high-quality demonstrations from contact-rich open-source datasets and generates pointmaps for every frame. With it, we mid-train \papername on 1,354 hours of multi-embodiment demonstrations that cover a broad range of tasks and environments, and continue training it on contact-rich data with diverse tactile sensors.
  \item \papername decodes actions with an ODE decoder in a single forward pass, which makes each action chunk $4.3\times$ faster than few-step flow decoding of the same model, with higher success.
  \item \papername achieves state-of-the-art results on UniVTAC (90.3\%) and OpenViTac (77.1\%) with a single checkpoint for all tasks, and fully seats the plug in 85\% of real-world insertion trials against 18.3\% for $\pi_{0.5}$. Ablations show that touch and geometry are complementary, with touch improving both property perception and insertion and geometry driving precise insertion.
\end{itemize}
\section{Related Works}
\label{sec:related_works}

\paragraph{World action models.}
World action models generate future observations together with actions, so that the policy learns how the world responds to its motion and not only which action to take~\cite{uva,lingbotva,dreamzero,flux3action}. Built on video generation models, they inherit a strong prior on how scenes evolve and transfer it to robot control. Generating the future, however, is expensive. Every action chunk requires denoising future video over many steps, which adds latency that limits how fast the policy can react. Fast-WAM~\cite{fastwam} shows that most of the benefit of video prediction comes from training, so imagination can be skipped at test time, and Flash-WAM~\cite{flashwam} reduces the sampling cost through modality-aware distillation. Most of these models also predict only what the cameras see. Recent work extends the predicted world beyond appearance to depth, 3D structure and semantic features~\cite{xwam,alignment,alignment2,dreamvla}, which gives the policy the spatial understanding needed to align objects precisely.

\paragraph{Tactile world action models.}
Visuotactile manipulation combines scene observations with local contact feedback to support fine-grained perception and control~\cite{survey}. Tactile-VLA~\cite{tactilevla} fuses touch into a vision-language-action model with a hybrid position-force controller, and N$_0$-VTLA~\cite{n0vtla} trains a vision-tactile-language-action model on large-scale visuotactile data. Recent works further integrate touch into world action models, through an asymmetric attention that keeps scarce tactile data from disrupting the visual dynamics~\cite{tactilewam}, contact-gated fusion~\cite{dreamtac}, mechanics-aware tactile futures~\cite{tacwam}, implicit tactile dynamics~\cite{tacdyn}, or large-scale training across six embodiments with an asymmetric Mixture of Transformers~\cite{n0twam}. Together, these approaches incorporate touch in different ways, but none of them models the 3D geometry of the scene, which precise contact-rich control needs together with touch to align the parts, detect slip and confirm that an insertion is seated. \papername is a unified world action model that predicts appearance, geometry, semantics and touch, and pairs a flow-matching objective that learns the world with a one-pass ODE decoder~\cite{odepolicy} for low-latency control.

\begin{figure*}[!ht]
    \centering
    \includegraphics[width=0.99\linewidth]{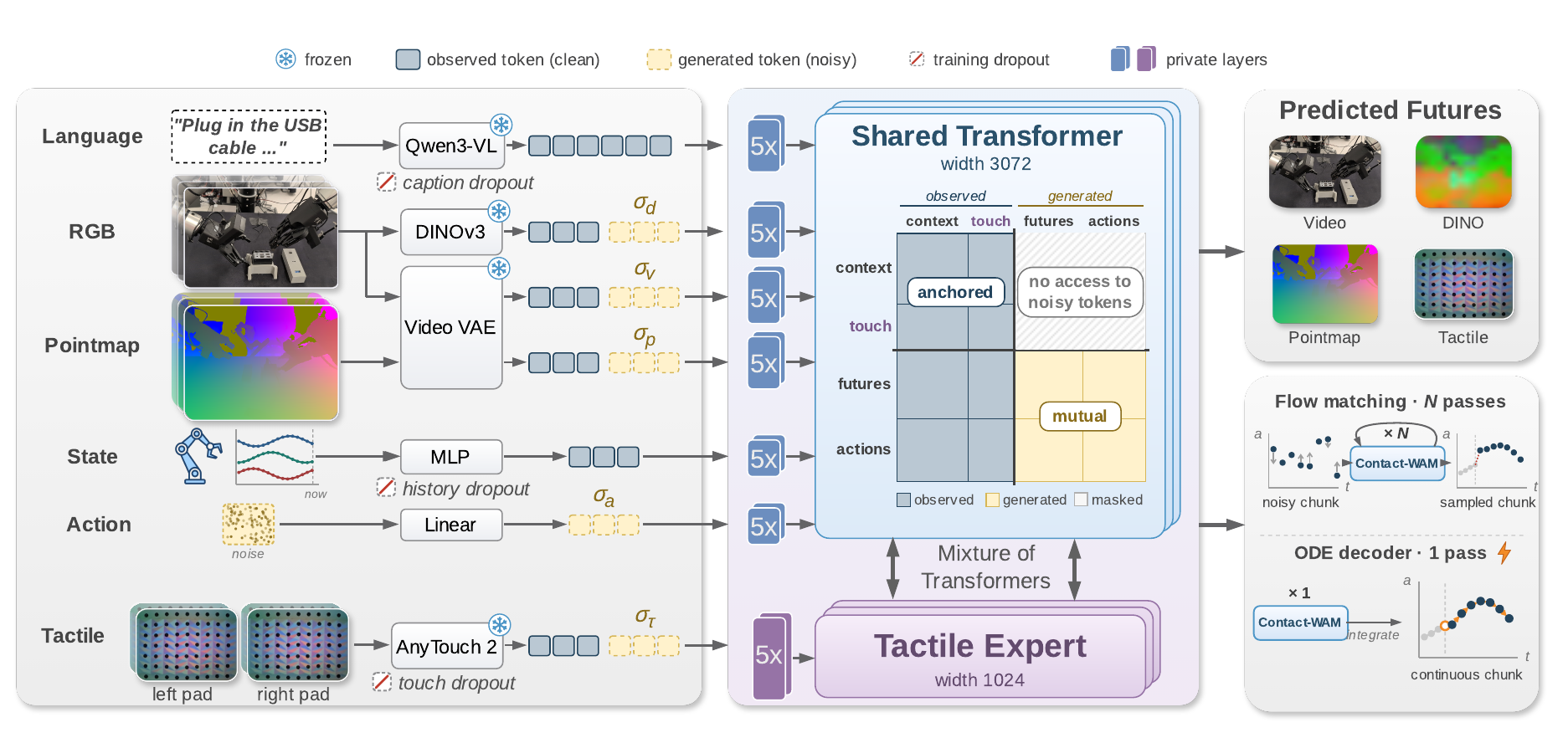}
    \caption{\textbf{\papername architecture.} Each input is encoded by a frozen encoder or a learned projection, and every generated stream is noised at its own level $\sigma$. After five private layers per stream, the non-tactile streams are processed by a shared transformer, and touch by a tactile expert connected to it through a Mixture of Transformers. The attention mask lets the observed context read only observed tokens, while generated futures and actions attend to each other. Actions are decoded in a single pass by an ODE decoder that integrates the chunk.}
    \label{fig:architecture}
\end{figure*}
\section{Contact-WAM}
\label{sec:method}

We present \papername, a unified world action model that jointly predicts the future appearance, 3D geometry, semantic features and touch of a scene together with actions. We first formulate this as a joint generative problem over all streams (\cref{sec:formulation}) and describe the architecture that processes them (\cref{sec:architecture}), with a tactile expert that gives touch its own capacity (\cref{sec:tactile}). We then explain how actions are decoded in a single pass with an ODE decoder (\cref{sec:decoding}), and how we curate the data for mid-training and continual training (\cref{sec:data}).

\subsection{Problem Formulation}
\label{sec:formulation}

At time $t$, the robot receives a language instruction $\ell$, RGB images $o^{v}_t$, its proprioceptive state $o^{q}_t$ and, optionally, tactile images $o^{\tau}_t$. From the RGB images we derive dense semantic features $o^{d}_t$ and a pointmap $o^{p}_t$ that encodes per-pixel scene geometry. Given this context $O_t$, \papername generates the future $x^{m}$ of each modality over a horizon $H$, together with a chunk of $K$ actions $x^{a} = a_{t+1:t+K}$, by modeling
\begin{equation}
\begin{gathered}
   O_t = \{\, \ell,\; o^{v}_t,\; o^{p}_t,\; o^{d}_t,\; o^{q}_t,\; o^{\tau}_t \,\}, \\
  p\big(X \mid O_t\big), \quad X = \{x^{m}\}_{m \in \mathcal{G}}, \quad \mathcal{G} = \{v, p, d, \tau, a\}.
\end{gathered}
\label{eq:joint}
\end{equation}
When an embodiment has no tactile sensors, $o^{\tau}_t$ and $x^{\tau}$ are simply omitted. When it has them, touch appears twice, once as an observation that conditions every prediction and once as a future the model has to imagine, so the actions are generated together with the contact they will produce.

We learn \cref{eq:joint} with flow matching. Each generated stream is noised as $x^{m}_{\sigma_m} = (1-\sigma_m)\,x^{m} + \sigma_m\,\epsilon^{m}$, with $\epsilon^{m} \sim \mathcal{N}(0, I)$ and a noise level $\sigma_m \in [0, 1]$. The model is a single network $u_\theta$ with parameters $\theta$, the transformer described in \cref{sec:architecture}. It takes the noisy streams $X_{\sigma} = \{x^{m}_{\sigma_m}\}_{m \in \mathcal{G}}$, their noise levels $\boldsymbol{\sigma} = \{\sigma_m\}_{m \in \mathcal{G}}$ and the context $O_t$, and predicts one velocity per stream, written $u^{m}_\theta$ for stream $m$. Each prediction is regressed onto the velocity $\epsilon^{m} - x^{m}$ that carries the clean stream to its noise,
\begin{equation}
  \mathcal{L}_{\text{FM}} = \mathbb{E}\Big[\sum_{m \in \mathcal{G}} \lambda_m \big\| u^{m}_\theta(X_{\sigma}, \boldsymbol{\sigma}, O_t) - (\epsilon^{m} - x^{m}) \big\|^2\Big],
  \label{eq:fm}
\end{equation}
where $\lambda_m$ weights modality $m$.

Crucially, we noise each modality independently. Its noise level $\sigma_m$ is drawn from a logit-normal distribution with a modality-specific shift, regardless of the other streams. Every stream can therefore be clean, partly noisy, or pure noise ($\sigma_m = 1$, unknown), so one network learns both the joint distribution and its conditionals.

\subsection{Architecture}
\label{sec:architecture}

\papername consists of a shared transformer $\theta_s$ and a tactile expert $\theta_\tau$, connected through a Mixture of Transformers (MoT) (\cref{fig:architecture}), so that $\theta = \{\theta_s, \theta_\tau\}$. The shared transformer has width 3072 and processes every non-tactile stream, while the tactile expert processes touch (\cref{sec:tactile}). In $\theta_s$, every stream first passes through five private blocks that attend only within the stream and are modulated by its own noise level. The tokens of all streams are then concatenated into one sequence and processed by $L = 28$ shared blocks, in which each stream keeps its own modulation and output head. The private blocks bring each stream into a common representation, and the shared blocks fuse the modalities. Only the video and action streams of the shared transformer are initialized from the video-action model F3A~\cite{flux3action}, and the tactile expert is trained from scratch.

The instruction is encoded by a frozen Qwen3-VL~\cite{bai2025qwen3} text encoder, the RGB images and the pointmap by the frozen video VAE of F3A~\cite{flux3action}, and the semantic features by a frozen DINOv3~\cite{dinov3}, while the state and the actions are mapped to tokens by learned projections. The pointmap tokens share positions with the RGB tokens, so the appearance and the geometry of each pixel stay aligned. To share one model across robots, the actions of every embodiment are expressed in a canonical space of end-effector poses and gripper apertures for up to two arms, and the state is read by a small adapter per embodiment that fuses its end-effector pose and joint positions into one token per control tick.

We design the attention mask $\mathcal{M}$ of the shared blocks around the split into the observed context $O_t$ and the generated set $X$ (\cref{fig:attention_masks} in the appendix). Observed tokens read only observed tokens, so the context is never affected by noisy tokens. For each training sample, a random subset of the futures is selected for the actions to read. The actions and the selected futures attend to each other and to the context, so the predicted futures are conditioned on the motion that produces them. The remaining futures read the context, the actions and each other, but neither the actions nor the selected futures read them. They are still denoised and supervised, so the same model can also generate actions without any future. Together with the independent noise levels of \cref{sec:formulation}, this trains the actions to rely on any subset of futures at any noise level, from fully generated to entirely unknown.   

Finally, a single frame does not reveal how the scene and the robot are moving, so we give the context a short memory. The state token is replaced by the last sixteen control ticks of commanded and measured state, and past RGB frames from up to one second earlier join the observed video. All memory tokens are placed at their negative times on the shared temporal axis of the positional encoding and belong to the observed context under $\mathcal{M}$. During training, the memory is replaced by copies of the current observation in part of the samples, as at the start of an episode, so the policy does not depend on it.

\subsection{Tactile Expert}
\label{sec:tactile}

Each gel image is encoded by the frozen tactile encoder $E_\tau$ of AnyTouch~2~\cite{anytouch2} into a $4 \times 4$ grid of features, and every cell becomes one token, so each sensor pad contributes sixteen tokens per time step. Writing $I^{\tau}_{t}$ for the gel images of all pads at control tick $t$, the observed and the future touch are
\begin{equation}
  o^{\tau}_t = \big\{ E_\tau\big(I^{\tau}_{t+\Delta k}\big) \big\}_{k=-4}^{0}, \quad
  x^{\tau} = \big\{ E_\tau\big(I^{\tau}_{t+\Delta k}\big) \big\}_{k=1}^{8},
  \label{eq:touch}
\end{equation}
with a stride of $\Delta = 4$ ticks. The four past steps give touch a short memory, as for the video and the state, and the eight future steps cover the action chunk, so the model predicts touch in the same feature space it observes. Tactile tokens share the temporal axis of the positional encoding with the video and the actions, so touch, vision and motion at the same instant are aligned in attention, and each pad has its own positional index, so one model handles grippers with one or two sensors.

Tactile tokens are never processed by the weights of $\theta_s$. They are processed by $\theta_\tau$, a narrower transformer (width 1024 dimension against 3072) with five private layers followed by $L = 28$ layers, each paired with one shared block. In block $b$, the two sides normalize, project and apply their feed-forward layers with their own weights, but attend jointly over all tokens,
\begin{equation}
  \big[H_b,\, T_b\big] = \mathrm{MoT}_b\big(H_{b-1},\, T_{b-1};\ \theta_s^{b},\, \theta_\tau^{b},\, \mathcal{M}\big),
  \label{eq:mot}
\end{equation}
where $H_b$ and $T_b$ are the non-tactile and tactile tokens after block $b$, and the observed and future touch follow $\mathcal{M}$ as part of the context and the generated set. Touch therefore has its own capacity for its sparse, contact-driven signal while the other streams and touch still read each other through the joint attention. Since only part of the robots carry tactile sensors, touch is removed from 15\% of the training samples (\cref{fig:attention_masks}b in the appendix), so the same model serves robots with and without sensors.

\begin{table*}[!ht]
  \caption{Success rate on the UniVTAC simulation benchmark. Multi-task marks methods that use a single checkpoint for all tasks. The best result in each column is in bold. $^\ddag$Average over the six reported tasks.}
  \label{tab:univtac}
  \centering
  \small
  \setlength{\tabcolsep}{3pt}
  \begin{tabular}{lcccccccccc}
    \toprule
    \textbf{Method} & \hd{Multi-}{task}
      & \hd{Lift}{Bottle} & \hd{Insert}{Tube} & \hd{Insert}{Hole} & \hd{Grasp}{Classify}
      & \hd{Pull-out}{Key} & \hd{Put}{Bottle} & \hd{Insert}{HDMI} & \hd{Lift}{Can}
      & \hd{Avg.\ SR}{(\%) $\uparrow$} \\
    \midrule
    \multicolumn{11}{l}{\textit{Vision-language-action models}} \\
    $\pi_{0.5}$~\cite{pi05} & \xmark & 100 & 74 & 25 & 49 & 35 & 34 & 8 & 72 & 49.6 \\
    InternVLA-A1.5~\cite{internvla} & \xmark & 58 & 95 & 93 & 86 & 66 & 37 & 12 & 90 & 67.1 \\
    FTP-1~\cite{fpt} & \xmark & 97 & 79 & 64 & 99 & 48 & 47 & 4 & 65 & 62.9 \\
    SimpleTouch~\cite{simpletouch} & \xmark & 100 & 100 & 85 & -- & 62 & 50 & -- & 68 & 77.5$^\ddag$ \\
    T-Rex~\cite{trex} & \xmark & 99 & 95 & 100 & 95 & 99 & 79 & 8 & 75 & 81.3 \\
    N$_0$-VTLA~\cite{n0vtla} & \xmark & 99 & 99 & 95 & 100 & 99 & 60 & 25 & 88 & 83.1 \\
    \midrule
    \multicolumn{11}{l}{\textit{World action models}} \\
    Fast-WAM~\cite{fastwam} & \xmark & 21 & 98 & 66 & 72 & 73 & 35 & 19 & 0 & 48.0 \\
    LingBot-VA~\cite{lingbotva} & \xmark & 0 & 96 & 42 & 17 & 58 & 0 & 38 & 0 & 31.4 \\
    TacDyn-WAM~\cite{tacdyn} & \xmark & 97 & 97 & 91 & 99 & 97 & 72 & 12 & 87 & 81.5 \\
    N$_0$-TWAM~\cite{n0twam} & \xmark & 58 & 98 & 99 & 94 & 79 & 87 & \textbf{68} & \textbf{93} & 84.5 \\
    \midrule
    \rowcolor{oursrow}
    \textbf{\papername} & \cmark & \textbf{100} & \textbf{100} & \textbf{100} & \textbf{100} & \textbf{100} & \textbf{88} & 46 & 88 & \textbf{90.3} \\
    \bottomrule
  \end{tabular}
\end{table*}

\subsection{Action Decoding}
\label{sec:decoding}

A world action model trained with flow matching decodes actions by integrating $x^{a} \sim \mathcal{N}(0, I)$ over $N$ Euler steps of $u^{a}_\theta$, so every action chunk costs $N$ passes of the full model. \papername instead decodes actions with an ODE decoder~\cite{odepolicy} that integrates the motion itself and needs a single pass. We run $u_\theta$ once with the actions and the futures at pure noise, so that the last hidden state $c_k$ of the $k$-th action token carries the instruction, the scene and the sensed touch. A small network $f_\phi$ reads $c_k$ and integrates the chunk one control tick at a time,
\begin{equation}
  \hat a_k = \hat a_{k-1} + f_\phi\big(c_k,\, s,\, \hat a_{k-1}\big), \qquad k = 1, \dots, K,
  \label{eq:ode}
\end{equation}
where $s$ is a projection of the state $o^{q}_t$. Integration starts from the command the arm is currently tracking, so consecutive chunks join without jumps. The field $f_\phi$ moves only the arm, while a separate head predicts the absolute gripper apertures from $c_k$ and $s$ at every tick.

The decoder is trained together with the rest of the model, and $\mathcal{L}_{\text{FM}}$ is kept on every stream, including the actions. In half of the samples, the action noise level is set to $\sigma_a = 1$, as at inference, and the decoder is supervised on the demonstrated chunk $a^{\star}$. Since the errors of an integrated chunk accumulate over time, the decoder is supervised on the first $S = 8$ ticks. Integration starts from the demonstrated previous action shifted by a random perturbation $\delta$, and the target returns to the demonstration at a rate $\gamma$,
\begin{equation}
  \mathcal{L}_{\text{ODE}} = \mathbb{E}\Big[\sum_{k=1}^{S} \big\| \hat a_k - \big(a^{\star}_k + \gamma^{\,k}\,\delta\big) \big\|^2\Big],
  \label{eq:ode_loss}
\end{equation}
so that the field learns to pull a drifted command back to the demonstration. We draw $\delta$ with a standard deviation of 1.5\,cm in translation and 0.045\,rad in rotation, and set $\gamma = 0.7$. The total loss is $\mathcal{L}_{\text{FM}} + \mathcal{L}_{\text{ODE}}$.

\subsection{Training Data}
\label{sec:data}

Before fine-tuning on a benchmark, \papername is trained in two stages on real-robot visuotactile demonstrations. Mid-training uses 1,354 hours of open-source demonstrations from four robot configurations, the single-arm UR5e, Flexiv Rizon4s and ARX X5 and the dual-arm ARX X5, and every episode pairs RGB video with touch at the gripper. The tasks range from pick-and-place and sorting to insertion and cable handling, which gives the model diversity in tasks, environments and embodiments. Continual training then shifts the mixture toward contact, with 88 hours of contact-rich demonstrations that include two tactile sources unseen in mid-training, which adds diversity in tactile sensors. None of these datasets provides depth, so following previous works~\cite{flexpi}, we estimate a pointmap for every frame with Depth Anything 3~\cite{da3}, a monocular geometry model, and use it as the target of the pointmap stream. Further details of the training data are given in \cref{sec:supp_midtrain}.

Real-robot data at this scale contains recording faults, such as frozen video, broken timestamps and joint jumps, that harm a model predicting actions and future observations jointly. We therefore filter every episode with 41 rules in three stages (more details are provided in \cref{sec:supp_filtering}). Integrity checks reject episodes with missing, malformed or inconsistent streams. Frame-level rules, calibrated on per-robot statistics, flag kinematic violations, signal spikes and corrupted frames, and an episode is rejected when more than 3\% of its frames are flagged. A final audit removes episodes with inconsistent gripper conventions. Filtering keeps 73\% of the mid-training episodes and 74\% of the hours.

\section{Experiments}
\label{sec:experiments}

We evaluate \papername on two visuotactile simulation benchmarks, UniVTAC~\cite{univtac} and OpenViTac~\cite{openvitac}, and on two contact-rich insertion tasks with a real robot. On each benchmark, we train \emph{a single checkpoint on all tasks}, while prior methods train a separate policy for each task, and \papername still outperforms them on both benchmarks (\cref{sec:main_results}). In the real world, it outperforms $\pi_{0.5}$ on both tasks and relies on touch to fully seat the plug (\cref{sec:real_robot}). We further study the effect of mid-training and continual training, the contribution of each modality, and the speed of the ODE decoder (\cref{sec:ablation}).

\paragraph{Experimental Setup.}
We evaluate on UniVTAC~\cite{univtac}, with eight visuotactile manipulation tasks, and OpenViTac~\cite{openvitac}, with eleven tasks in four categories, property perception (PP), fragility-aware interaction (FA), contact-rich manipulation (CR) and precision insertion (PR), using 50 episodes per task with fixed seeds (\cref{sec:supp_bench}). Baseline results are taken from the respective papers, where a separate policy is trained for each task, while we fine-tune \papername once on all tasks of each benchmark (\cref{sec:supp_finetune}). In the real world, we compare with $\pi_{0.5}$~\cite{pi05} and N$_0$-TWAM~\cite{n0twam} fine-tuned on the same demonstrations, over 30 trials per method and task (\cref{sec:supp_real}).

\begin{figure}[!t]
  \centering
  \includegraphics[width=\linewidth]{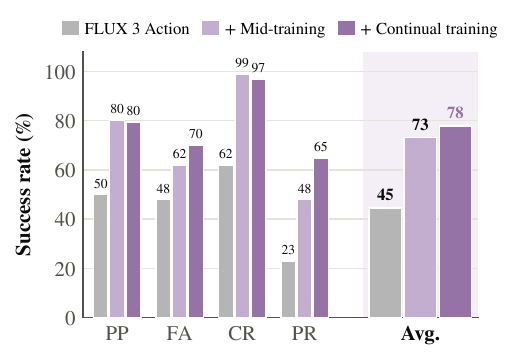}
  \caption{Ablation of the training stages on OpenViTac.}
  \label{fig:abl_training}
\end{figure}

\begin{table*}[!ht]
  \caption{Success rate on the OpenViTac simulation benchmark. Multi-task marks methods that use a single checkpoint for all tasks.}
  \label{tab:openvitac}
  \centering
  \small
  \setlength{\tabcolsep}{3pt}
  \begin{tabular}{lccccccccccccc}
    \toprule
    & & \multicolumn{5}{c}{\textbf{PP}} & \textbf{FA} & \multicolumn{2}{c}{\textbf{CR}} & \multicolumn{3}{c}{\textbf{PR}} & \\
    \cmidrule(lr){3-7} \cmidrule(lr){8-8} \cmidrule(lr){9-10} \cmidrule(lr){11-13}
    \textbf{Method} & \hd{Multi-}{task} & \textbf{WC} & \textbf{HC} & \textbf{RC} & \textbf{RR} & \textbf{ECS}
      & \textbf{GC} & \textbf{GA} & \textbf{PD} & \textbf{USB} & \hd{Block}{v1} & \hd{Block}{v2}
      & \hd{Avg.\ SR}{(\%) $\uparrow$} \\
    \midrule
    \multicolumn{14}{l}{\textit{Vision-language-action models}} \\
    $\pi_{0.5}$~\cite{pi05} & \xmark & 53 & 60 & 64 & 52 & 48 & 39 & 87 & 99 & 14 & 9 & 9.3 & 48.6 \\
    InternVLA-A1.5~\cite{internvla} & \xmark & 53 & 76 & 65 & 77 & 47 & 53 & 79 & 98 & 3 & 6 & 9.3 & 51.5 \\
    FTP-1~\cite{fpt} & \xmark & 61 & 100 & 100 & 78 & 50 & 60 & 83 & 94 & 27 & 12 & 8.3 & 61.2 \\
    OpenVTLA~\cite{openvitac} & \xmark & \textbf{89} & 99 & 100 & \textbf{90} & \textbf{73} & \textbf{69} & 91 & 99 & 27 & 11 & 8.0 & 68.7 \\
    \midrule
    \multicolumn{14}{l}{\textit{World action models}} \\
    Fast-WAM~\cite{fastwam} & \xmark & 49 & 84 & 67 & 7 & 9 & 50 & 51 & 88 & 6 & 0 & 0 & 37.4 \\
    LingBot-VA~\cite{lingbotva} & \xmark & 50 & 44 & 39 & 40 & 44 & 22 & 59 & 15 & 2 & 2 & 6.0 & 29.4 \\
    \midrule
    \rowcolor{oursrow}
    \textbf{\papername} & \cmark & 44 & \textbf{100} & \textbf{100} & 70 & 50 & 66 & \textbf{100} & \textbf{100} & \textbf{58} & \textbf{78} & \textbf{82} & \textbf{77.1} \\
    \bottomrule
  \end{tabular}
\end{table*}

\begin{table}[t]
\caption{Real-world insertion success over 30 trials per method and task. \emph{No rim} and \emph{After rim} split the trials by whether the plug hits the rim of the port, \emph{Final} is the overall success rate (\%), and \emph{Avg.} averages the two tasks.}
\centering
\footnotesize
\setlength{\tabcolsep}{2.5pt}
\begin{tabular}{@{}lccccccc@{}}
\toprule
 & \multicolumn{3}{c}{\textbf{USB}} & \multicolumn{3}{c}{\textbf{Ethernet}} & \\
\cmidrule(lr){2-4}\cmidrule(lr){5-7}
\textbf{Method} & \hd{No}{rim} & \hd{After}{rim} & \hd{Final}{(\%)} & \hd{No}{rim} & \hd{After}{rim} & \hd{Final}{(\%)} & \hd{Avg.}{(\%)} \\
\midrule
$\pi_{0.5}$~\cite{pi05}    & 5/14  & 2/16  & 23 & 4/5 & 0/25  & 13 & 18.3 \\
N$_0$-TWAM~\cite{n0twam}   & 1/1    & 5/29  & 20 & 7/7 & 16/23 & 77 & 48.3 \\
\papername{} w/o touch     & 8/8   & 1/22  & 30 & 2/3 & 6/27  & 27 & 28.3 \\
\rowcolor{oursrow}
\papername                 & \textbf{15/15} & \textbf{12/15} & \textbf{90} & \textbf{5/5} & \textbf{19/25} & \textbf{80} & \textbf{85.0} \\
\bottomrule
\end{tabular}
\label{tab:real_robot}
\end{table}


\subsection{Simulation Results}
\label{sec:main_results}

\paragraph{UniVTAC.}
\cref{tab:univtac} reports results on UniVTAC. With a single checkpoint for all eight tasks, \papername reaches an average success rate of 90.3\%, 5.8 points above N$_0$-TWAM (84.5\%), the strongest baseline, and above every policy trained separately for each task. It solves five of the eight tasks in every episode, including lifting the bottle and pulling out the key, where N$_0$-TWAM succeeds in 58\% and 79\% of the episodes. HDMI insertion, the task with the tightest tolerance, remains the hardest for all methods, and \papername succeeds in 46\% of the episodes against 68\% for N$_0$-TWAM.

\paragraph{OpenViTac.}
\cref{tab:openvitac} reports results on OpenViTac. With a single checkpoint for all eleven tasks, \papername reaches an average success rate of 77.1\%, 8.4 points above OpenVTLA (68.7\%), the strongest baseline. The largest gains are on precision insertion, where \papername succeeds in 58\%, 78\% and 82\% of the USB, Block v1 and Block v2 episodes, while no baseline exceeds 27\%, 12\% and 9.3\%. These tasks require aligning the part with the slot under contact, and the ablation in \cref{sec:ablation} shows that both the predicted geometry and touch contribute to this gain. \papername also solves the hardness and roughness classification tasks and both contact-rich manipulation tasks. Its main weakness is on tasks that compare several objects by touch, such as weight classification (44\%) and empty-can selection (50\%), where OpenVTLA remains stronger.

\subsection{Real-Robot Experiments}
\label{sec:real_robot}

\begin{figure*}
    \centering
    \includegraphics[width=0.84\linewidth]{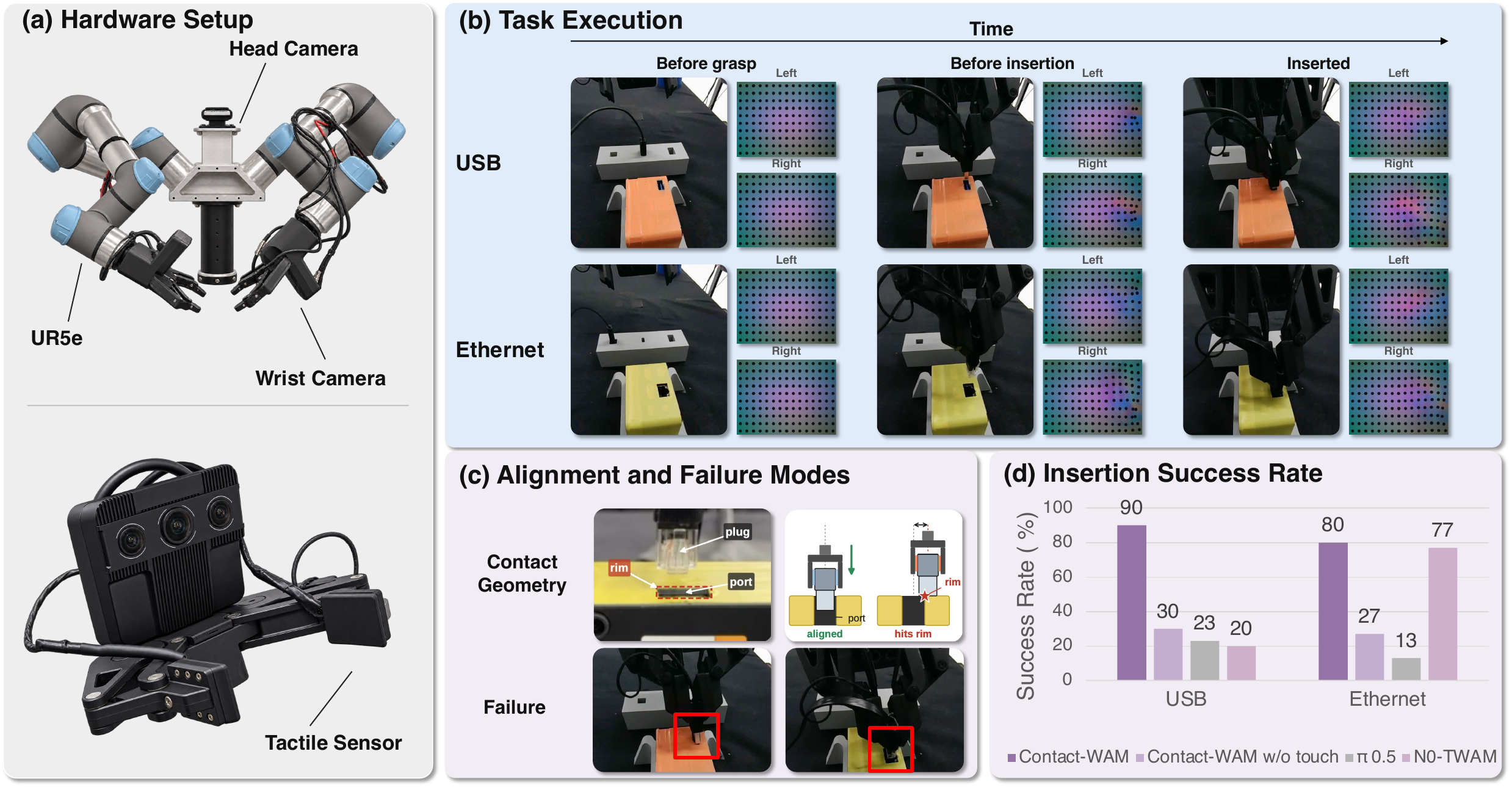}
    \caption{
\textbf{Real-robot evaluation on USB and Ethernet insertion tasks.}
    (a) Hardware setup with UR5e manipulators, head and wrist cameras,
    and fingertip tactile sensors.
    (b) Representative execution sequences with corresponding rendered
    tactile observations from the left and right fingers of the same gripper.
    (c) Top: plug--port contact geometry and a schematic contrasting
    aligned insertion with rim contact under lateral misalignment.
    Bottom: representative failure cases involving unresolved misalignment
    or incomplete seating, with red boxes highlighting the plug--port interface.
    (d) Insertion success rates over 30 trials per method and task,
    comparing \papername{}, the same checkpoint with tactile input removed
    at inference, $\pi_{0.5}$, and N$_0$-TWAM.
    }
\label{fig:real_world}
\end{figure*}

We evaluate two connector-insertion tasks on a UR5e arm, inserting a USB plug and an Ethernet plug into the ports of a mini PC (\cref{fig:real_world}). Both are contact-rich. The plug hides the port from the cameras during the final approach, and the clearance is small enough that a slightly misaligned plug stops on the rim of the port. The Ethernet plug must also be pushed until its latch engages. The policy observes a head camera, two wrist cameras, one of which looks down the gripper at the port, and a tactile sensor on each gripper finger. Further details of the hardware, the demonstrations and the protocol are provided in \cref{sec:supp_real}.

\cref{tab:real_robot} reports the real-world results. \papername fully seats the plug in 90\% of the USB trials and 80\% of the Ethernet trials, while $\pi_{0.5}$, fine-tuned on the same demonstrations, reaches 23\% and 13\%. Touch accounts for most of this gap. When we remove the tactile input from the same checkpoint, success falls to 30\% and 27\%, close to $\pi_{0.5}$.  N$_0$-TWAM, which also takes touch as input, reaches 20\% and 77\%. On USB its plug hits the rim in 29 of the 30 trials and it recovers in only 17\% of them, so averaged over the two tasks it reaches 48.3\%, against 85\% for \papername. To see where touch helps, we split the trials by whether the plug hits the rim of the port on its way in. A rim contact means the plug arrived slightly misaligned, typically 1--4\,mm off, and the policy has to notice the contact and correct the offset before the plug can enter. When the plug reaches the port without hitting the rim, \papername succeeds in every trial. After a rim contact, it corrects the offset and fully seats the plug in 80\% of the cases on USB and 76\% on Ethernet, sometimes by lifting and re-aligning it. Without touch, the same checkpoint recovers in only 5\% and 22\% of these cases and keeps pushing against the rim, since the plug hides the port from the cameras and vision alone cannot reveal the remaining offset.

\begin{table}[t]
  \caption{Effect of each modality on OpenViTac (success rate, \%). H/R denotes hardness and roughness classification.}
  \label{tab:abl_modality}
  \centering
  \small
  \setlength{\tabcolsep}{5pt}
  \begin{tabular}{lccccc}
    \toprule
    & \multicolumn{2}{c}{\textbf{Insertion}} & & & \\
    \cmidrule(lr){2-3}
    \textbf{Model} & \textbf{USB} & \textbf{Block} & \textbf{H/R} & \textbf{Others} & \textbf{Avg.} \\
    \midrule
    \rowcolor{oursrow}
    \papername & \textbf{58.0} & \textbf{79.8} & \textbf{100} & 71.7 & \textbf{77.1} \\
    \quad w/o touch & 38.0 & 71.3 & 56.0 & \textbf{73.7} & 66.8 \\
    \quad w/o pointmap & 28.0 & 62.0 & 100 & 67.7 & 68.9 \\
    \quad w/o DINO & 42.0 & 73.3 & 100 & 72.2 & 74.7 \\
    \bottomrule
  \end{tabular}
\end{table}

\subsection{Ablation Study}
\label{sec:ablation}

\paragraph{Training stages.}
\cref{fig:abl_training} compares models fine-tuned on OpenViTac from different stages of our training, all with the same recipe and decoded by flow matching. Starting directly from F3A, the policy reaches 44.6\%, since the pointmap, DINO and tactile streams have never been trained together with the actions. Mid-training on 1,354 hours of multi-embodiment demonstrations raises success to 73.2\%, and continual training on contact-rich data adds another 4.6 points, reaching 77.8\%. The gain of continual training is largest on precision insertion (from 47.9\% to 64.8\%).

\paragraph{Modalities.}
\cref{tab:abl_modality} removes one modality at a time. Since touch is dropped during training, we remove it at inference from the same checkpoint, while the pointmap and DINO variants are fine-tuned without the stream. The benefits of touch and geometry vary across tasks, and both improve insertion performance. Without touch, the average falls from 77.1\% to 66.8\%, mostly because hardness and roughness classification fall from 100\% to 56\%. Without the pointmap, the average falls to 68.9\%, this time on insertion, where USB insertion falls from 58\% to 28\% and block insertion from 79.8\% to 62.0\%. Removing DINO features has a smaller effect and lowers the average to 74.7\%, mostly on USB insertion.

\begin{figure}[t]
  \centering
  \includegraphics[width=0.95\linewidth]{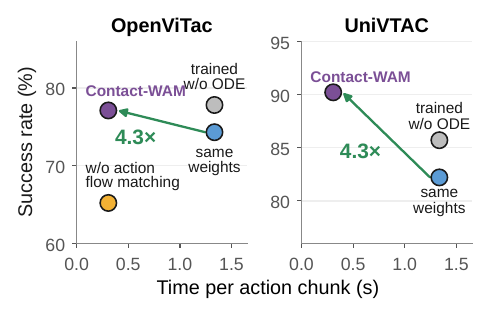}
  \caption{Success rate against the time per action chunk on one NVIDIA B300 (end-to-end). }
  \label{fig:abl_decoder}
\end{figure}

\paragraph{ODE decoding.}
\cref{fig:abl_decoder} compares the ODE decoder of \papername with flow decoding, which integrates the actions over $N = 10$ passes of the model. On one NVIDIA B300, the ODE decoder computes an action chunk in 0.31\,s including the frozen encoders, against 1.34\,s for flow decoding, a $4.3\times$ speed-up ($8.4\times$ for the model alone). The speed-up comes without a loss in success. We first decode the same weights of \papername by flow matching instead of the ODE decoder, which lowers success from 77.1\% to 74.3\% on OpenViTac and from 90.3\% to 82.2\% on UniVTAC, where flow decoding fails on most HDMI insertions. We then train a model with the same recipe but without the ODE decoder, and decode it by flow matching. It reaches 77.8\% on OpenViTac and 85.7\% on UniVTAC, so the ODE decoder matches it on OpenViTac and exceeds it on UniVTAC at a quarter of the time per chunk. Finally, we train \papername without the flow-matching loss on the actions, keeping the ODE decoder and the flow-matching loss on all other streams. Its average on OpenViTac falls to 65.2\%, with block insertion falling from 79.8\% to 19.3\%, which shows that the flow-matching objective on the actions remains useful even though the actions are decoded by the ODE decoder at inference.

\section{Conclusion}
\label{sec:conclusion}
We present \papername, a unified world action model that jointly predicts the future appearance, 3D geometry, semantic features and touch of a scene with actions. A tactile expert connected through a Mixture of Transformers, mid-training and continual training on curated visuotactile data, and a single-pass ODE decoder together allow one checkpoint to outperform policies trained separately for each task on two visuotactile benchmarks, and to fully seat real-world connectors that a vision-only policy rarely inserts. Our ablations show that geometry drives precise alignment, while touch is essential for perceiving object properties and correcting misalignment after contact. A limitation is that tasks which compare several objects by touch, such as weight classification, remain difficult. Future work includes scaling the visuotactile data across more sensors and embodiments and evaluating \papername on a broader range of real-world contact-rich tasks.

\section*{LLM Usage Statement}
We used Claude (Anthropic), an LLM-based assistant, in the following ways. For writing, it helped draft and edit text in all sections, which the authors revised and verified. For figures, it wrote the plotting scripts for the ablation figures and edited the layout and labels of the diagrams. For experiments, it wrote scripts that tally evaluation results from logged episodes and measure decoding latency, and it helped check reported baseline protocols against their source papers. 
We used ChatGPT (OpenAI) to assist with editing manuscript
text and figure captions.
The authors made all scientific decisions, reviewed and
revised the AI-assisted content, verified all reported
numbers, citations, and claims, and take full responsibility
for the work.

{
    \small
    \bibliographystyle{ieeenat_fullname}
    \bibliography{main}
}

\clearpage
\setcounter{page}{1}
\twocolumn[{%
  \centering
  {\Large\textbf{\thetitle}\\[0.5em]Supplementary Material\\[1em]}
  \captionsetup{type=table}
  \captionof{table}{Mid-training data before and after filtering. All sources are OpenNeoData real-robot recordings at 30\,Hz with tactile sensors.}
  \label{tab:supp_midtrain_data}
  \small
  \begin{tabular}{@{}llcrrrrr@{}}
    \toprule
    & & & \multicolumn{2}{c}{Before filtering} & \multicolumn{3}{c}{After filtering} \\
    \cmidrule(lr){4-5} \cmidrule(lr){6-8}
    Dataset & Robot & Arms & Hours & Episodes & Hours & Episodes & Frames (M) \\
    \midrule
    OpenNeo UR & UR5e & 1 & 691.8 & 32,987 & 576.5 & 27,647 & 62.26 \\
    OpenNeo Flexiv & Flexiv Rizon4s & 1 & 411.9 & 20,851 & 384.4 & 19,558 & 41.52 \\
    OpenNeo ARX-5 single & ARX X5 & 1 & 76.7 & 5,178 & 63.5 & 4,069 & 6.86 \\
    OpenNeo ARX-5 dual & ARX X5 & 2 & 660.4 & 31,993 & 329.9 & 15,168 & 35.63 \\
    \midrule
    Total & & & 1,840.8 & 91,009 & 1,354.3 & 66,442 & 146.27 \\
    \bottomrule
  \end{tabular}
  \vspace{1em}
}]
\appendix


\section{Training Data}
\label{sec:supp_midtrain}

\subsection{Overview}
\label{sec:supp_data_overview}
Before fine-tuning on a benchmark, \papername is trained in two stages on real-robot demonstrations. Only the video and action streams of the shared transformer start from F3A~\cite{flux3action}. The tactile expert, the pointmap and DINO streams with their private blocks, the state adapters and the per-stream modulation are newly initialized and first trained in mid-training. Mid-training uses 1,354 hours of open-source visuotactile demonstrations from four robot configurations that remain after filtering (\cref{sec:supp_midtrain_data}). Continual training then runs for 8,000 updates on 88 hours of tactile data weighted toward contact-rich tasks (\cref{sec:supp_posttrain_data}). \cref{sec:supp_filtering} describes the filtering, which applies to the real-robot data of both stages, and \cref{sec:supp_finetune} gives the training settings of all stages.

\subsection{Data Filtering}
\label{sec:supp_filtering}
Real-robot data at this scale contains recording faults that are hard to see in aggregate statistics but harm a model that predicts actions and future observations jointly, such as frozen video while the arm moves, joint jumps and inconsistent gripper conventions. We therefore filter every real-robot episode used in mid-training and continual training, before splitting it into training and held-out episodes, with a pipeline of 41 rules in three stages (\cref{tab:supp_filter_rules}), followed by a separate audit of gripper conventions. Both stages use the same rules, but continual training applies them with stricter thresholds (\cref{sec:supp_posttrain_data}). The simulated demonstrations of UniVTAC and OpenViTac are used as released.

\begin{table}
  \caption{Composition of the mid-training data by task family.}
  \label{tab:supp_midtrain_families}
  \centering
  \small
  \begin{tabular}{@{}lrr@{}}
    \toprule
    Task family & Hours & Share (\%) \\
    \midrule
    Pick-and-place and storage & 429.5 & 31.7 \\
    Stacking and spatial arrangement & 249.0 & 18.4 \\
    Sorting and collection & 220.4 & 16.3 \\
    Liquid handling and food preparation & 108.8 & 8.0 \\
    Cloth, paper and bag manipulation & 92.9 & 6.9 \\
    Fine-contact assembly and insertion & 75.0 & 5.5 \\
    Surface cleaning and contact tools & 58.3 & 4.3 \\
    Contact-property discrimination & 28.6 & 2.1 \\
    Threaded fasteners & 26.6 & 2.0 \\
    Buttons, drawers, lids and locks & 23.8 & 1.8 \\
    Cable handling & 15.1 & 1.1 \\
    Drawing and writing & 11.3 & 0.8 \\
    Other & 15.1 & 1.1 \\
    \midrule
    Total & 1,354.3 & 100.0 \\
    \bottomrule
  \end{tabular}
\end{table}

\begin{table*}[t]
  \caption{Filtering rules, grouped by stage. Thresholds are set per robot and are frozen before the exclusion stage.}
  \label{tab:supp_filter_rules}
  \centering
  \small
  \begin{tabular}{llp{11.2cm}}
    \toprule
    \textbf{Stage} & \textbf{Group} & \textbf{Check} \\
    \midrule
    Raw integrity & Database & Unique episode and frame keys, valid camera and source references \\
    & Streams & Required RGB and tactile streams present, declared types and widths, finite values \\
    & Timing & Increasing clocks, no large gaps, consistent timestamps \\
    & Kinematics & Orthonormal stored rotations; adjacent joint jump $\le 0.3$\,rad \\
    \midrule
    Shared statistics & Motion & Joint and end-effector velocity, acceleration and jerk; command--state agreement \\
    & Vision & Luminance, sharpness, optical flow, blockiness and color per camera \\
    & References & Median, MAD and quantiles frozen per robot, task and camera \\
    \midrule
    Exclusion & Physical limits & Measured joint positions outside actuator limits (episode) \\
    & Dynamics & Joint and end-effector speed, acceleration or jerk above robot limits (frame) \\
    & Signal health & Median-filter spikes, positions outside frozen workspace bounds, stuck sensors (frame) \\
    & Frozen video & Video frozen for $\ge 0.2$\,s while the robot moves (frame) \\
    & Image quality & Black, uniform or blurred frames; corruption confirmed by $\ge 2$ independent signals (frame) \\
    & Adequacy & Missing instruction, implausible task duration, total joint motion $< 0.25$\,rad (episode) \\
    & Aggregation & Reject episodes with $> 3\%$ flagged frames; trim static start and end segments \\
    \bottomrule
  \end{tabular}
\end{table*}

\begin{table}[t]
  \caption{Episodes removed at each filtering step for the mid-training data.}
  \label{tab:supp_filter_waterfall}
  \centering
  \small
  \begin{tabular}{lrr}
    \toprule
    \textbf{Step} & \textbf{Removed} & \textbf{Remaining} \\
    \midrule
    Raw data & & 91,009 \\
    Gripper convention (UR) & 3,821 & 87,188 \\
    Raw integrity & 23 & 87,165 \\
    Episode-level rules & 2,763 & 84,402 \\
    Frame damage ($>3\%$) & 14,506 & 69,896 \\
    Incomplete features & 3,454 & 66,442 \\
    \midrule
    Hours & & 1,354.3 \\
    \bottomrule
  \end{tabular}
\end{table}

\paragraph{Raw integrity.} Inexpensive checks on the raw tables reject an episode outright when its database keys or camera references are inconsistent, a required RGB or tactile stream is missing or malformed, values are missing or non-finite, timestamps are not increasing or contain large gaps, stored rotations are not orthonormal, or adjacent measured joint positions jump by more than 0.3\,rad.

\paragraph{Shared statistics.} On the surviving episodes we compute, once per dataset, the statistics that the next stage compares against: joint and end-effector velocity, acceleration and jerk, command--state agreement, per-camera luminance, sharpness, optical flow and blockiness, and episode duration. Robust references (median, MAD and quantiles) are then frozen per robot, task and camera. This stage removes no data.

\paragraph{Exclusion rules.} Rules in the third stage mark individual frames or whole episodes. Frame-level rules flag frames that exceed the robot's joint or end-effector speed, acceleration or jerk limits, contain local signal spikes, leave the frozen workspace bounds, show frozen video while the robot moves for at least 0.2\,s, or are black, uniform, blurred or corrupted. Visual corruption must be supported by at least two independent signals. Episode-level rules reject measured joint positions outside the actuator limits, missing or placeholder instructions, durations outside the task's reference range, and episodes whose joints move less than 0.25\,rad in total. An episode is rejected when more than 3\% of its frames are flagged. Static segments at the start and end of accepted episodes are trimmed, removing 1\% of their frames.

\paragraph{Gripper-convention audit.} Separately from the 41 rules, we compare each episode's gripper command with the measured opening and exclude 3,821 UR episodes whose commands follow an inconsistent convention (reversed or compressed closing amount, or mixed units).

\begin{table}[t]
  \caption{Composition of the continual-training data by task family.}
  \label{tab:supp_posttrain_families}
  \centering
  \small
  \begin{tabular}{@{}lrr@{}}
    \toprule
    \textbf{Task family} & \textbf{Episodes} & \textbf{Hours} \\
    \midrule
    Fine-contact assembly and insertion & 4,307 & 42.1 \\
    Cable handling & 901 & 15.4 \\
    Threaded fasteners & 358 & 11.6 \\
    Liquid handling and food preparation & 136 & 8.0 \\
    Contact-property discrimination & 330 & 5.9 \\
    Buttons, drawers, lids and locks & 489 & 3.0 \\
    Cloth, paper and bag manipulation & 180 & 2.0 \\
    \midrule
    Total & 6,701 & 88.0 \\
    \bottomrule
  \end{tabular}
\end{table}

\paragraph{Outcome.} \cref{tab:supp_filter_waterfall} shows where mid-training episodes are removed. Frame damage is the dominant cause (14,506 episodes), mostly in the dual-arm ARX X5 recordings, whose 660 hours shrink to 330. In total, filtering keeps 66,442 of 91,009 mid-training episodes (73\%) and 1,354 of 1,841 hours (74\%). The OpenNeoData episodes of continual training come from this filtered pool and are filtered again with stricter thresholds, as are the two tactile sources added in continual training; OpenViTac (real), for example, keeps 294 of 299 episodes.

\begin{table*}[t]
  \caption{Continual-training data after filtering and task selection. All sources are recorded at 30\,Hz with visuotactile sensors.}
  \label{tab:supp_posttrain_data}
  \centering
  \small
  \begin{tabular}{@{}llcrrr@{}}
    \toprule
    \textbf{Dataset} & \textbf{Robot} & \textbf{Arms} & \textbf{Episodes} & \textbf{Hours} & \textbf{Frames (M)} \\
    \midrule
    OpenNeo UR & UR5e & 1 & 3,457 & 40.0 & 4.32 \\
    OpenNeo Flexiv & Flexiv Rizon4s & 1 & 1,625 & 22.5 & 2.43 \\
    OpenNeo ARX-5 dual & ARX X5 & 2 & 769 & 12.5 & 1.35 \\
    Xense Flexiv & Flexiv Rizon & 2 & 136 & 8.0 & 0.86 \\
    OpenNeo ARX-5 single & ARX X5 & 1 & 420 & 3.9 & 0.42 \\
    OpenViTac (real) & Franka & 1 & 294 & 1.1 & 0.12 \\
    \midrule
    Total & & & 6,701 & 88.0 & 9.50 \\
    \bottomrule
  \end{tabular}
\end{table*}

\subsection{Mid-training Data}
\label{sec:supp_midtrain_data}
The mid-training data consists of 66,442 episodes from OpenNeoData, recorded on single-arm UR5e, Flexiv Rizon4s and ARX X5 robots and on a dual-arm ARX X5 setup, all at 30\,Hz with the same type of tactile sensor at the gripper (\cref{tab:supp_midtrain_data}). We split it randomly by episode into 63,121 training episodes (1,286.8 hours) and 3,321 held-out episodes (67.6 hours). We assign each native task instruction to one task family by manual review (\cref{tab:supp_midtrain_families}). Pick-and-place, stacking and sorting account for 66\% of the hours, and the contact-rich families (fine-contact assembly and insertion, surface cleaning, contact-property discrimination, threaded fasteners and cable handling) for 15\%.

\subsection{Continual-training Data}
\label{sec:supp_posttrain_data}
Continual training starts from the final mid-training checkpoint. Both stages train on visuotactile demonstrations with nearly the same setup (\cref{sec:supp_finetune}), so they differ mainly in their data. Mid-training data is broad: it varies tasks, environments and embodiments, but every episode is recorded with the same type of tactile sensor and two thirds of the hours are pick-and-place, stacking and sorting. Continual-training data is smaller, focused on contact and of higher quality, and its variety lies in the tactile sensors.

It uses 6,701 episodes (88 hours) from three datasets, all with touch (\cref{tab:supp_posttrain_data}): contact-rich OpenNeoData tasks on the UR5e (40.0 hours), Flexiv Rizon4s (22.5 hours) and single- and dual-arm ARX X5 robots (16.4 hours), bimanual Xense Flexiv recordings (8.0 hours), and OpenViTac (real)~\cite{openvitac} (1.1 hours). Xense Flexiv and OpenViTac (real) use tactile sensors that mid-training does not see, so the tactile expert learns from more than one sensor. From the filtered OpenNeoData, we keep only contact-rich task families. Fine-contact assembly and insertion, cable handling, threaded fasteners and contact-property discrimination make up 85\% of the hours (\cref{tab:supp_posttrain_families}).

We filter this data more strictly than the mid-training data. It passes the same rules (\cref{sec:supp_filtering}) with tighter thresholds, so that a small, touch-focused mixture is not dominated by noisy recordings.

\section{Training Details}
\label{sec:supp_finetune}

\begin{figure*}[t]
    \centering
    \includegraphics[width=0.8\linewidth]{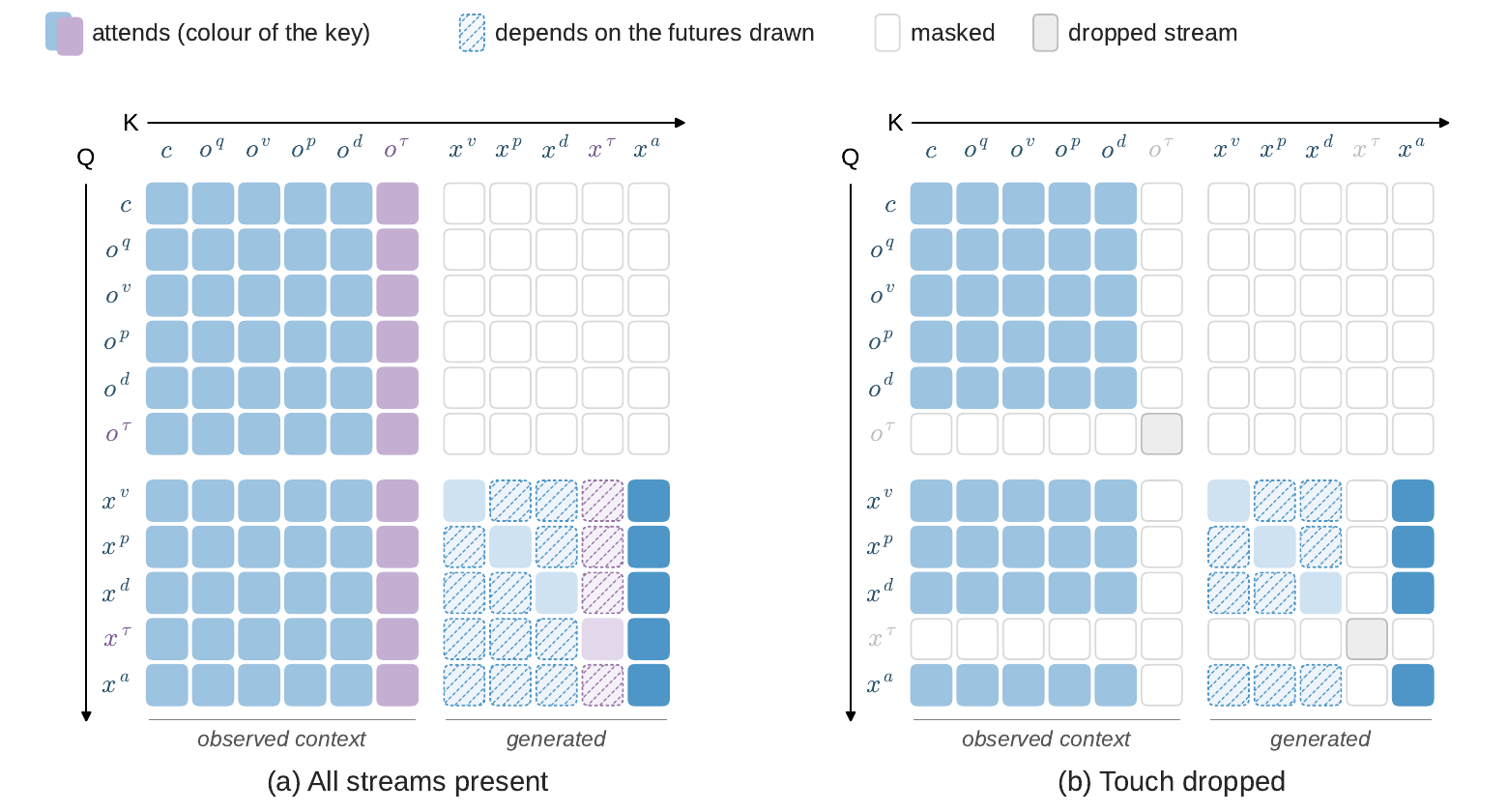}
    \caption{\textbf{Attention mask $\mathcal{M}$ of the shared blocks.} Rows are queries and columns are keys, grouped into the observed context $O_t$ and the generated set $X$ of futures and actions. The observed context reads only itself. The actions and the futures selected for each training sample attend to each other and to the context, while the unselected futures read the context, the actions and each other but are read by neither. (a) All streams present. (b) Touch dropped, where the observed and future touch are removed from attention.}
\label{fig:attention_masks}
\end{figure*}

All stages train the same model with the same objective, except that the ODE decoder is added at fine-tuning. They differ in their data (\cref{sec:supp_midtrain}), their length and their learning rates. \cref{tab:supp_model} lists the model configuration and \cref{tab:supp_objective} the settings of the objective.

\subsection{Model}
\label{sec:supp_model}
\papername processes five generated streams (video, pointmap, DINO, touch and actions) in two transformers coupled by joint attention. The shared transformer, of width 3072, gives every non-tactile stream five private blocks, its own modulation and its own output head, and fuses all streams in 28 shared blocks. The tactile expert, of width 1024, has five private layers and 28 layers paired with the shared blocks (\cref{eq:mot}). Every stream draws its own noise level and is modulated by it, and the mask $\mathcal{M}$ (\cref{fig:attention_masks}) controls which streams the actions read. Only the video and action streams start from F3A~\cite{flux3action}, which is used as an initialization. The ODE decoder is a separate network of width 512 that reads the last hidden states of the action tokens, together with a small head for the gripper apertures. The decoder is the only part of the model that is trained from scratch at fine-tuning; all other weights come from the continual-training checkpoint. In total the model has 10.4 billion trainable parameters. The text encoder, the video VAE, DINOv3 and the tactile encoder are frozen.

\begin{table}[t]
  \caption{Model configuration.}
  \label{tab:supp_model}
  \centering
  \small
  \setlength{\tabcolsep}{4pt}
  \begin{tabular}{@{}ll@{}}
    \toprule
    \textbf{Component} & \textbf{Setting} \\
    \midrule
    Shared transformer & width 3072, 5 private + 28 shared blocks \\
    Tactile expert & width 1024, 5 private + 28 paired layers \\
    ODE decoder & width 512, gripper head \\
    Trainable parameters & 10.4\,B \\
    \midrule
    Actions & 20-D canonical space, two arms \\
    & (3-D position, 6-D rotation, aperture) \\
    Action chunk $K$ & 32 ticks at 30\,Hz (1.07\,s) \\
    State memory & 16 control ticks \\
    Video memory & frames 8, 16 and 32 ticks back \\
    Touch & 4 past, 8 future steps, stride 4 \\
    & $4 \times 4$ tokens per pad and step \\
    Pointmap & log depth, 0.1 to 2.0\,m \\
    \bottomrule
  \end{tabular}
\end{table}

\subsection{Objective}
\label{sec:supp_objective}
For each stream $m$, a value $u \sim \mathcal{N}(0, 1)$ is drawn and mapped to the noise level $\sigma_m = s_m\,\bar\sigma / (1 + (s_m - 1)\,\bar\sigma)$ with $\bar\sigma = 1/(1 + e^{-u})$, so a larger shift $s_m$ places more samples at high noise. The actions use $s_a = 3$ and all futures $s = 6$, and the loss weights $\lambda_m$ of \cref{eq:fm} keep the actions dominant (\cref{tab:supp_objective}). For each sample, every future is selected for the actions to read with its own probability, 0.5 for video, pointmap and DINO and 0.7 for touch (\cref{fig:attention_masks}). Touch is present, as input and as a future, in 85\% of the samples and removed from attention in the rest (\cref{fig:attention_masks}b). The memory of past states and frames is replaced by copies of the current observation in 30\% of the samples, and the instruction is dropped in 10\%. On OpenViTac, the touch loss of a sample counts four times when its gel images show a contact event, so the rare moments of contact are not outweighed by free motion.

The ODE decoder is trained on half of the samples, in which the action noise level is set to $\sigma_a = 1$ (\cref{sec:decoding}). Integration starts from the demonstrated previous action shifted by a random perturbation $\delta$, drawn in every decoder sample, and the target returns to the demonstration at rate $\gamma = 0.7$ per tick (\cref{eq:ode_loss}). The decoder loss covers the first $S = 8$ ticks of the 32-tick chunk and is added to $\mathcal{L}_{\text{FM}}$ with weight 1. At inference, integration starts from the command the arm is currently tracking.

\begin{table}[t]
  \caption{Objective settings, shared by all stages unless noted.}
  \label{tab:supp_objective}
  \centering
  \small
  \setlength{\tabcolsep}{3pt}
  \begin{tabular}{@{}lccccc@{}}
    \toprule
    & \textbf{Action} & \textbf{Video} & \textbf{Pointmap} & \textbf{DINO} & \textbf{Touch} \\
    \midrule
    Noise shift $s_m$ & 3 & 6 & 6 & 6 & 6 \\
    Loss weight $\lambda_m$ & 1.0 & 0.2 & 0.15 & 0.05 & 0.05 \\
    Selected for actions & -- & 0.5 & 0.5 & 0.5 & 0.7 \\
    Present & 1.0 & 1.0 & 1.0 & 1.0 & 0.85 \\
    \midrule
    \multicolumn{6}{@{}l}{ODE decoder: 50\% of samples, segments of 8 ticks, $S = 8$,} \\
    \multicolumn{6}{@{}l}{\quad $\delta$: 1.5\,cm and 0.045\,rad std., $\gamma = 0.7$, weight 1.0} \\
    \multicolumn{6}{@{}l}{Memory dropout 0.3, instruction dropout 0.1} \\
    \bottomrule
  \end{tabular}
\end{table}

\begin{figure*}
    \centering
    \includegraphics[width=0.95\linewidth]{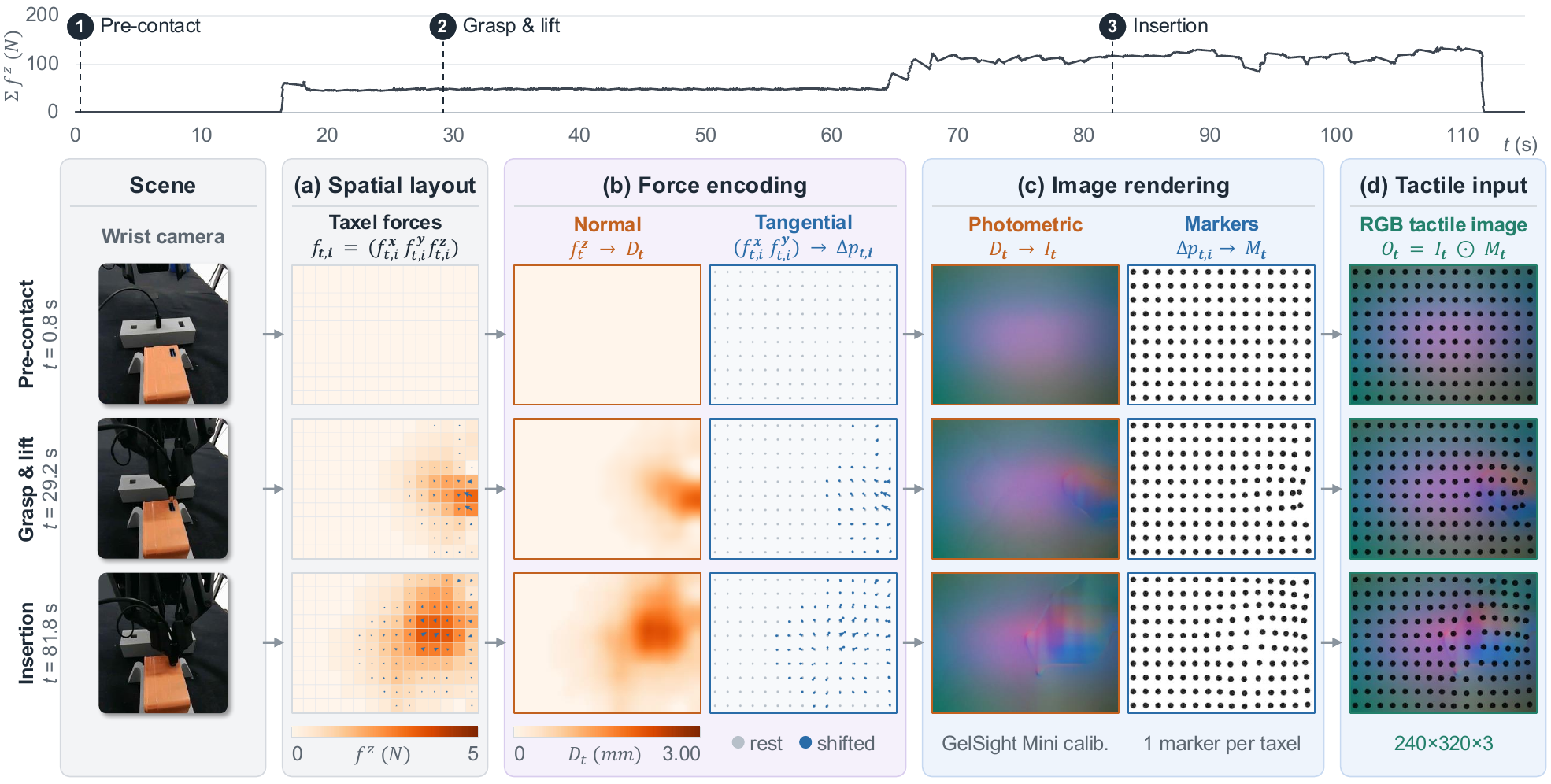}
    \caption{%
    \textbf{Force-to-image tactile mapping.}
Top: total normal force on one tactile pad during a USB-insertion
trial. The three selected frames correspond to the rows below:
(1)~pre-contact, (2)~grasp and lift, and (3)~insertion.
\textbf{(a)}~Taxel forces $\mathbf{f}_{t,i}$ on the
$15 \times 10$ pad layout. Colors indicate normal forces
$f^{z}_{t,i}$, and arrows indicate shear forces
$(f^{x}_{t,i}, f^{y}_{t,i})$.
\textbf{(b)}~Normal forces are mapped to a virtual indentation
field $D_t$, and shear forces to marker displacements
$\Delta\mathbf{p}_{t,i}$.
\textbf{(c)}~Taxim-style photometric rendering with visuotactile
calibration assets produces $I_t$, while the displaced markers
define the mask $M_t$.
\textbf{(d)}~The resulting RGB tactile observation
$O_t = I_t \odot M_t$, with resolution
$240 \times 320 \times 3$, is provided to \papername.}
\label{fig:Force-to-Image}
\end{figure*}

\subsection{Training Stages}
\label{sec:supp_train_settings}
All stages use AdamW with $\beta = (0.9, 0.99)$, weight decay 0.05 and gradient clipping at norm 1.0, with parameters stored in float32 and computed in bfloat16. We keep a power-function exponential moving average of the weights with relative width 0.05 and use it for every evaluation.

\paragraph{Mid-training.} Mid-training runs for 50,000 updates on the filtered data of \cref{sec:supp_midtrain_data}, with a global batch of 768 on 24 B300 GPUs. The learning rate warms up to $5 \times 10^{-5}$ over 1,500 updates, rises to a peak of $7.5 \times 10^{-5}$ after 10,000 updates and decays over the last 10,000, and the output heads train at five times the rate of the transformer.

\paragraph{Continual training.} Continual training runs for 8,000 updates on the data of \cref{sec:supp_posttrain_data} with the settings of mid-training, except for a batch of 256 on 8 B300 GPUs, a peak learning rate of $5 \times 10^{-5}$ and a decay over the last 2,400 updates.

\paragraph{Fine-tuning.} For each simulation benchmark we fine-tune one model on the demonstrations of all its tasks, starting from the continual-training checkpoint, for 8,000 updates on UniVTAC and 5,000 on OpenViTac, with a batch of 512 on 8 B300 GPUs. The transformer, the output heads and the tactile expert train at $5 \times 10^{-5}$, and the newly initialized ODE decoder at five times this rate, $2.5 \times 10^{-4}$. The rate rises linearly over 300 updates, stays constant, and decays linearly to zero over the last 600 updates.

\section{Benchmarks and Evaluation Protocol}
\label{sec:supp_bench}

\paragraph{UniVTAC.}
UniVTAC~\cite{univtac} contains eight single-arm visuotactile tasks: grasping and classifying an object, inserting an HDMI connector, a peg into a hole and a tube, lifting a bottle and a can, pulling out a key, and placing a bottle on a shelf. Contact feedback matters most for tight-tolerance insertion, especially of the HDMI connector.

\paragraph{OpenViTac.}
OpenViTac~\cite{openvitac} contains eleven tasks in four categories. The five property-perception (PP) tasks require recognizing an object property by touch: weight, hardness and roughness classification (WC, HC, RC), regrasping guided by roughness (RR), and selecting the empty can among full ones (ECS). The fragility-aware (FA) task grasps a chip without breaking it (GC). The contact-rich (CR) tasks are gear assembly (GA) and pulling a drawer (PD), and the precision-insertion (PR) tasks insert a USB plug and a block into a slot in two versions (Block v1 and v2). In several PP tasks, the scene looks the same for every possible answer, so only touch can tell them apart.

\paragraph{Protocol.}
Both benchmarks run in Isaac Sim (version 4.5 for OpenViTac and 5.1 for UniVTAC) and use their own success checks. Each task is evaluated on 50 fixed seeds. UniVTAC evaluation is done on RTX PRO 6000 and OpenViTac on NVIDIA L40S GPUs. All our models use the same seeds, so the comparisons between our variants are paired. The policy receives the camera images, the gel images of the tactile sensors and the robot state. At each step it predicts a chunk of 32 actions at 30\,Hz with the ODE decoder, executes the first eight and predicts again. Variants decoded by flow matching use $N = 10$ integration steps unless stated otherwise. The average success rate is the unweighted mean over tasks. With 50 episodes per task, its binomial standard error is 1.6 points on OpenViTac and 1.2 points on UniVTAC, below the margins of \papername over the strongest baselines (8.4 and 5.8 points). On UniVTAC we report the checkpoint after 7,000 fine-tuning updates. Baseline results are taken from the respective papers, which evaluate a separate policy for each task.

\section{Real-World Experiments}
\label{sec:supp_real}

\subsection{Hardware and Observations}
The platform is a UR5e arm with a parallel gripper that carries a tactile sensor on each finger. The policy observes a head camera and two wrist cameras, one of which looks down the gripper at the port, together with the tactile signals of both fingers, the end-effector pose and the gripper opening, all at 30\,Hz. Each sensor provides a grid of triaxial force readings, which we convert into visuotactile images (\cref{sec:tactile_mapping}), so the real sensor enters \papername through the same frozen tactile encoder as in simulation and in training.

\subsection{Tasks and Demonstrations}
Both tasks insert a plug into the ports of an unmodified mini PC, with off-the-shelf cables. Each trial starts from the same home pose. The robot picks the plug from a holder, carries it to the port and inserts it. For USB insertion, the clearance is small enough that a plug misaligned by a few millimeters stops on the rim of the port. For Ethernet (RJ45) insertion, the plug must in addition be pushed until its latch engages.

\subsection{Fine-tuning}
Starting from the continual-training checkpoint, we fine-tune a single \papername model on the demonstrations of both tasks for 8,000 updates with a global batch size of 512. As in the simulation experiments, the tactile input is dropped with probability 0.15, so the model also learns to act without touch.

\subsection{Baseline}
We compare with $\pi_{0.5}$~\cite{pi05} without tactile input, the only input it supports. We fine-tune all its weights on the same episodes, trims and held-out splits as \papername, with the same schedule and batch size and a learning rate of $5\times10^{-5}$. It receives the same three cameras at $224\times224$, the end-effector pose, the gripper opening and the task instruction, and predicts the same action target as \papername, 32 steps at 30\,Hz of end-effector pose relative to the current pose, together with a gripper command.

We also compare with N$_0$-TWAM~\cite{n0twam}, a world action model that takes touch as input. We fine-tune it on the same demonstrations with its original released training recipe.

\subsection{Evaluation Protocol}
Each method runs 30 trials per task. All policies receive the same observation history and execute the first 16 of their 32 predicted steps before replanning. An operator judges each trial, and a trial succeeds only when the plug is fully seated. Shallow insertions, in which the plug enters the port but is not fully seated, count as failures. The operator also records whether the plug touches the rim of the port before it enters, which gives the \emph{No rim} and \emph{After rim} split of \cref{tab:real_robot}. For the touch ablation, we run the same \papername checkpoint with the tactile input removed, keeping the weights, the prompts and the control stack unchanged. Since touch is dropped during fine-tuning, this input condition is within the training distribution.

\subsection{Force-to-Image Tactile Mapping}
\label{sec:tactile_mapping}

The frozen tactile encoder of \papername, taken from AnyTouch~2~\cite{anytouch2}, is pretrained on images from visuotactile sensors, which capture the deformation of an elastomer gel through an internal camera. The simulation benchmarks used in our evaluation, UniVTAC and OpenViTac, likewise provide image-based tactile observations. Our real-robot gripper, however, uses taxel-based sensors that output a sparse grid of three-axis forces. To reuse this encoder, we convert these measurements into synthetic tactile images, encoding normal forces through the photometric appearance of a virtual deformed surface and shear forces through marker displacements (\cref{fig:Force-to-Image}). This mapping provides a common image-based representation across sensor modalities; it is not intended to reproduce the physical response of a visuotactile sensor.

\begin{table*}[t]
    \caption{Ablations on OpenViTac, success rate (\%) per task. \emph{w/o touch} removes touch at inference from the same checkpoint. \emph{w/o action flow matching} is trained without the flow-matching loss on the actions and decoded by the ODE decoder.}
  \label{tab:supp_ovt_pertask}
  \centering
  \small
  \setlength{\tabcolsep}{6pt}
  \begin{tabular}{@{}lcccccccccccc@{}}
    \toprule
    & \multicolumn{5}{c}{\textbf{PP}} & \textbf{FA} & \multicolumn{2}{c}{\textbf{CR}} & \multicolumn{3}{c}{\textbf{PR}} & \\
    \cmidrule(lr){2-6} \cmidrule(lr){7-7} \cmidrule(lr){8-9} \cmidrule(lr){10-12}
    \textbf{Model} & WC & HC & RC & RR & ECS & GC & GA & PD & USB & B1 & B2 & \textbf{Avg.} \\
    \midrule
    \papername & 44 & \textbf{100} & \textbf{100} & 70 & \textbf{50} & 66 & \textbf{100} & \textbf{100} & \textbf{58} & \textbf{78} & \textbf{82} & \textbf{77.1} \\
    \quad w/o touch & 56 & 56 & 56 & \textbf{72} & 50 & 64 & 100 & 100 & 38 & 66 & 77 & 66.8 \\
    \quad w/o action flow matching & \textbf{58} & 100 & 100 & 66 & 38 & \textbf{72} & 92 & 94 & 56 & 12 & 27 & 65.0 \\
    \bottomrule
  \end{tabular}
\end{table*}

\begin{table}[t]
  \caption{Success rate (\%) on OpenViTac and time per action chunk for different ways of decoding the actions. \emph{Insertion} averages USB, Block v1 and Block v2. Times are measured on one NVIDIA B300, end to end with the frozen encoders, as in \cref{fig:abl_decoder}.}
  \label{tab:supp_decoding}
  \centering
  \small
  \setlength{\tabcolsep}{4pt}
  \begin{tabular}{@{}llccc@{}}
    \toprule
    \textbf{Model} & \textbf{Decoding} & \textbf{Time (s)} & \textbf{Avg.} & \textbf{Insertion} \\
    \midrule
    \papername & ODE & \textbf{0.31} & 77.1 & \textbf{72.6} \\
    & flow, $N = 10$ & 1.34 & 74.3 & 61.8 \\
    & flow, $N = 2$ & 0.41 & 73.2 & 59.2 \\
    & flow, $N = 1$ & \textbf{0.31} & 71.4 & 57.0 \\
    \midrule
    w/o ODE decoder & flow, $N = 10$ & 1.34 & \textbf{77.8} & 64.8 \\
    & flow, $N = 2$ & 0.41 & 72.9 & 57.4 \\
    & flow, $N = 1$ & \textbf{0.31} & 51.5 & 20.3 \\
    \bottomrule
  \end{tabular}
\end{table}

\paragraph{Formulation.}
Let $\mathbf{f}_{t,i} =
(f^{x}_{t,i}, f^{y}_{t,i}, f^{z}_{t,i})$
denote the force measured at taxel $i$ at time $t$,
with compression taken as positive.
We arrange the normal forces on the sensor's taxel grid
and map them to a virtual indentation field:
\begin{equation}
  D_t = \frac{d}{F_z}\,
  \mathcal{U}\big(\min(f^{z}_{t}, F_z)\big),
  \label{eq:depth}
\end{equation}
where the minimum is applied element-wise,
$\mathcal{U}$ denotes bicubic upsampling to image resolution,
$F_z > 0$ is the normal-force saturation threshold,
and $d$ is the nominal indentation scale.

The shear component displaces one marker per taxel.
Marker $i$ has a rest position $\mathbf{p}^{0}_{i}$
at the center of its taxel cell in the image and moves to
$\mathbf{p}_{t,i} =
\mathbf{p}^{0}_{i} + \Delta\mathbf{p}_{t,i}$, where
\begin{equation}
  \Delta\mathbf{p}_{t,i}
  =
  \ell\,
  \frac{\mathbf{s}_{t,i}}
       {\max(F_s, \lVert \mathbf{s}_{t,i} \rVert_2)}.
  \label{eq:marker}
\end{equation}
Here, $\mathbf{s}_{t,i} =
(f^{x}_{t,i}, f^{y}_{t,i})$ expresses the shear in image
coordinates, following the axis correspondence between
the sensor and the image.
The constant $\ell$ is the marker spacing in pixels,
and $F_s > 0$ is the shear-force saturation threshold.
Marker displacement increases linearly with shear magnitude
up to $F_s$, then saturates at $\ell$ while preserving
the shear direction.

\paragraph{Rendering.}
We render the virtual indentation field using a Taxim-style
photometric model~\cite{si2022taxim} with sensor
calibration from TacEx~\cite{nguyen2024tacex},
producing an RGB image $I_t$.
The displaced markers define a multiplicative mask
$M_t \in [0,1]^{240 \times 320}$, with unit values outside
the markers and lower values inside them.
The encoder receives
\begin{equation}
  O_t = I_t \odot M_t,
  \label{eq:output}
\end{equation}
where the mask is broadcast across the RGB channels,
yielding $O_t \in \mathbb{R}^{240 \times 320 \times 3}$.

We set $F_z$ and $F_s$ once to the 99.9th percentiles
of the per-sample maximum normal-force and shear-force
magnitudes, respectively, in our recorded data.
These thresholds and all rendering constants are shared across all pads, tasks, and real-robot experiments.
The mapping requires no learned parameters and operates
deterministically on each frame, using the same transformation
during training and deployment.

\section{Additional Experiments}
\label{sec:supp_experiments}

\subsection{Decoding Steps}
\label{sec:supp_decoding}
\cref{fig:abl_decoder} of the main paper compares the ODE decoder only with flow decoding at $N = 10$ steps. \cref{tab:supp_decoding} adds flow decoding with fewer steps on OpenViTac, both for the weights of \papername and for the model trained without the ODE decoder. Fewer steps make flow decoding faster but less accurate. At $N = 1$, flow decoding is as fast as the ODE decoder (0.31\,s). The weights of \papername still reach 71.4\% with a single step, while the model trained without the ODE decoder falls to 51.5\%, with insertion at 20.3\%. The ODE decoder reaches 77.1\% in a single pass, and its insertion success (72.6\%) is the highest of all settings.

\subsection{Additional Simulation Evaluation}
\label{sec:supp_sim_eval}
\cref{tab:supp_seeds_f3a} reports two further evaluations on both benchmarks.
To confirm that the results do not depend on the particular seeds, we evaluate the same checkpoints of \papername on a second set of 50 seeds per task, disjoint from the first. On the second set, \papername reaches 73.8\% on OpenViTac and 89.0\% on UniVTAC and remains above the best prior methods, OpenVTLA (68.7\%) and N$_0$-TWAM (84.5\%). The tasks it solves in every episode on the first set, four on OpenViTac and five on UniVTAC, are again solved in every episode, and the differences come from tasks with intermediate success, mainly USB and HDMI insertion.

\begin{table}[t]
  \caption{Average success rate (\%) in simulation. \papername is evaluated on the seeds of the main paper and on a second, disjoint set of seeds with the same number of episodes. F3A is fine-tuned with its own code and recipe. OpenVTLA and N$_0$-TWAM are the best prior methods.}
  \label{tab:supp_seeds_f3a}
  \centering
  \small
  \setlength{\tabcolsep}{4pt}
  \begin{tabular}{@{}lcc@{}}
    \toprule
    \textbf{Model} & \textbf{OpenViTac} & \textbf{UniVTAC} \\
    \midrule
    \papername, main-paper seeds & \textbf{77.1} & \textbf{90.3} \\
    \papername, second seed set & 73.8 & 89.0 \\
    \midrule
    F3A~\cite{flux3action} & 60.9 & 78.3 \\
    OpenVTLA~\cite{openvitac} & 68.7 & -- \\
    N$_0$-TWAM~\cite{n0twam} & -- & 84.5 \\
    \bottomrule
  \end{tabular}
\end{table}

\papername starts its video and action streams from F3A~\cite{flux3action}. To measure what the rest of our model and training adds, we also fine-tune F3A itself on each benchmark with its released training code and recipe, from its released checkpoint and on the same demonstrations as \papername, as one policy for all tasks of the benchmark. F3A does not use touch, as in its original design. It reaches 60.9\% on OpenViTac and 78.3\% on UniVTAC, against 77.1\% and 90.3\% for \papername. This differs from the F3A initialization in \cref{fig:abl_training} (44.6\%), where the model of \papername is fine-tuned directly from F3A, so its pointmap, DINO and tactile streams start untrained.

On OpenViTac, \cref{tab:supp_ovt_pertask} breaks down two ablations of the main paper by task. Removing touch at inference from the same checkpoint lowers hardness and roughness classification from 100\% to 56\%, close to chance, and lowers all three insertion tasks, most strongly USB insertion (from 58\% to 38\%). Training without the flow-matching loss on the actions keeps the classification tasks but collapses block insertion from 78\% and 82\% to 12\% and 27\%, which shows that this loss shapes the representation that the ODE decoder reads, even though the actions are decoded by the ODE decoder at inference.

\begin{table}[t]
  \caption{Time per action chunk of the UniVTAC model with the ODE decoder as inference optimizations are added one after another, on one NVIDIA RTX PRO 6000 (median over 64 calls). The times in \cref{fig:abl_decoder} are measured without these optimizations on an NVIDIA B300.}
  \label{tab:supp_latency}
  \centering
  \small
  \setlength{\tabcolsep}{6pt}
  \begin{tabular}{@{}lc@{}}
    \toprule
    \textbf{Optimization} & \textbf{Time (ms)} \\
    \midrule
    Unoptimized & 708 \\
    \;\;+ Reuse of encodings & 434 \\
    \;\;+ Fast kernels, TF32, compiled enc. & 344 \\
    \;\;+ Compiled transformer, parallel enc. & 280 \\
    \;\;+ Single-frame video encoding & \textbf{214} \\
    \bottomrule
  \end{tabular}
\end{table}

\subsection{Inference Optimizations}
\label{sec:supp_latency}
The times in the main paper are measured without any inference optimization, for both the ODE decoder and flow decoding. \cref{tab:supp_latency} shows how far engineering alone reduces the time per chunk of the UniVTAC model with the ODE decoder, measured on one NVIDIA RTX PRO 6000. None of these optimizations changes the weights. The largest saving is in the video encoder. The memory frames of each step were already encoded at earlier steps, so only the newest frame is encoded and the others are reused, and the same holds for touch. The remaining optimizations use faster attention kernels and TensorFloat-32 matrix products, compile the video encoder and the transformer, build the attention masks once per call, and run the image and tactile encoders in parallel with the video encoder. Finally, the video encoder is causal in time and the model reads only the first latent of each clip, so we encode the single frame instead of the frame repeated to the clip length. Together these optimizations reduce the time per chunk from 708\,ms to 214\,ms, a $3.3\times$ speed-up, and the time of the video encoder from 459\,ms to 16\,ms, which leaves the transformer as the main cost. Reusing encodings, caching the masks and running the encoders in parallel compute exactly the same result. The other optimizations change the numerics slightly, with differences in the predicted actions of the same order as between two runs of the unoptimized model. In closed loop, the optimized model succeeds in 362 of the 400 UniVTAC episodes, against 361 without the optimizations. These optimizations do not depend on the decoder and apply equally to flow decoding.

\section{Limitations}
\label{sec:supp_limits}
Tasks that compare several objects by touch, such as weight classification and empty-can selection, remain the most difficult for \papername, since they require relating tactile signals across separate grasps rather than reacting to contact within one grasp. In addition, \papername has 10.4 billion trainable parameters, and with the ODE decoder the transformer is now the main cost at inference (\cref{sec:supp_latency}). Distilling it into a smaller model would reduce this cost and could bring \papername to smaller onboard GPUs, which we leave to future work.

\end{document}